\documentclass{article}

\usepackage{arxiv}

\usepackage[utf8]{inputenc} 
\usepackage[T1]{fontenc}    
\usepackage{hyperref}       
\usepackage{url}            
\usepackage{booktabs}       
\usepackage{amsmath,amssymb}
\usepackage{amsfonts}       
\usepackage{nicefrac}       
\usepackage{microtype}      
\usepackage{graphicx}
\usepackage[numbers, square, sort&compress]{natbib}
\usepackage{doi}

\title{When Continuous Latent Reasoning Fails: A Controlled Study of Representation Collapse}

\date{}

\usepackage{authblk}

\author[1,2]{%
	Khashayar Alavi%
}
\author[2,3]{%
	Moritz Lange
}
\author[1,2,3]{%
	Rafet Sifa
}

\affil[1]{University of Bonn, Germany}
\affil[2]{Fraunhofer IAIS, Sankt Augustin, Germany}
\affil[3]{Lamarr Institute for Machine Learning and Artificial Intelligence, Germany}

\renewcommand{\headeright}{}
\renewcommand{\undertitle}{}
\renewcommand{\shorttitle}{When Continuous Latent Reasoning Fails}

\hypersetup{
pdftitle={When Continuous Latent Reasoning Fails: A Controlled Study of Representation Collapse},
pdfsubject={cs.CL, cs.LG, cs.AI},
pdfauthor={Khashayar Alavi, Moritz Lange, Rafet Sifa},
pdfkeywords={large language models, continuous space reasoning, latent reasoning, representation collapse, chain-of-thought, efficient inference},
}

\begin{document}
\maketitle

\begin{abstract}
    Large language models can solve multi-step problems with explicit chain-of-thought reasoning, but generating these extra tokens makes inference slow and expensive, especially when an LLM processes many records in a big data analytics pipeline. Continuous latent reasoning skips the text: instead of a token, the model feeds a continuous vector, such as its last hidden state, back as its next input. Without the vocabulary as an anchor, these latent vectors can collapse. They can lose the information that separates one input from another, or the model can learn to ignore them. Because latent vectors cannot be read as text, such failures are hard to detect at scale. We organize continuous reasoning methods by strategy (compression, superposition and recurrence), architecture and training stage, define four collapse modes, and predict which mode each strategy should show. We test these predictions in a controlled small-scale study, fine-tuning GPT-2 (124M parameters) on synthetic arithmetic problems with four and six steps. The main finding is that the latent vectors work only when each of them receives its own training signal. Compression with a loss on every latent keeps 99\% accuracy on four-step problems and runs up to 3.2 times faster than CoT. Without this loss, compression and recurrence through a learned projection collapse: the model ignores its latents and does no better than with pause tokens, which carry no input-specific content. Recurrence on raw hidden states learns to use its latents only slowly. With four times the training, it reaches 61\% on four steps but only 35\% on six. Under superposition, which feeds back a weighted mix of token embeddings, the latents become more similar to each other only because averaging keeps the direction that all embeddings share, not because they collapse. Simple statistics over a batch of latents, which need no labels, detect collapsed latents but miss latents that carry wrong values.
\end{abstract}


\section{Introduction}
\label{sec:intro}

    Large language models (LLMs) solve complex problems mainly through explicit chain-of-thought (CoT) reasoning, which decomposes a query into discrete intermediate steps~\cite{DBLP:conf/nips/Wei0SBIXCLZ22, NEURIPS2023_271db992, chen2025reasoningerasurveylong, DBLP:conf/iclr/KhotTFF0CS23, DBLP:journals/corr/abs-2205-10625}. Generating every reasoning step as a sequence of tokens adds latency, and committing to one token per step can trap the model on a wrong path~\cite{NEURIPS2023_271db992, wang2023selfconsistencyimproveschainthought, lewis2026latentimplicit}. In big data analytics pipelines, this cost grows with the number of records or queries that the LLM processes~\cite{DBLP:conf/mlsys/LiuBKCSPCMSGZ25, DBLP:journals/pvldb/PatelJPGAGZ25}.

    Latent reasoning methods add computation through inserted pause or trigger tokens, but they still feed discrete tokens back~\cite{DBLP:conf/iclr/GoyalJRMKN24, DBLP:journals/corr/abs-2404-15758, DBLP:journals/corr/abs-2405-08644, DBLP:journals/corr/abs-2510-13879, DBLP:journals/corr/abs-2505-12629}. \textit{Continuous space reasoning} removes this restriction. The model feeds a continuous vector, such as its last hidden state $\mathbf{h}_t \in \mathbb{R}^d$, back as the next input, and a single state can hold a superposition of several reasoning traces~\cite{DBLP:journals/corr/abs-2412-06769, DBLP:conf/emnlp/ShenYZHDH25, wu-etal-2025-parallel, DBLP:journals/corr/abs-2509-23365}. Without the constraint of language, however, the trajectories become prone to representational collapse. Studies that scale continuous reasoning in depth, capacity or inference budget report the same symptoms: loss of semantic expressivity, premature commitment to one path, bypass of the latent channel and poor discriminability between trajectories. Each study treats them as a side effect of its own method~\cite{DBLP:journals/corr/abs-2509-20317, DBLP:journals/corr/abs-2509-23365, DBLP:journals/corr/abs-2604-06374, DBLP:journals/corr/abs-2510-12167}. Existing taxonomies organize the field by optimization granularity, pipeline stage or recurrence dimension, and none of them addresses representation collapse~\cite{DBLP:journals/corr/abs-2509-02350, DBLP:journals/corr/abs-2505-16782, DBLP:journals/corr/abs-2507-06203}.

    At pipeline scale, nobody can inspect individual trajectories, and continuous trajectories cannot be read as text. A continuous reasoning method is therefore trustworthy only if its failures follow from its design and can be detected without inspecting single trajectories. This paper tests whether they do. (i) We define continuous space reasoning and organize methods by architectural implementation, collapse mode, reasoning strategy and integration lifecycle (Section~\ref{sec:continuous_reasoning}). (ii) From the mechanism of each strategy and the failures that existing methods report, we predict its collapse mode and the effect of architecture and lifecycle (Section~\ref{sec:comparison}). (iii) We test these predictions in a controlled small-scale experiment on two chain lengths, with norm-controlled and null-calibrated diagnostics, a supervision control, and we relate collapse to latency (Section~\ref{sec:experiments}). In compression, whether the latent channel works depends on whether each latent receives its own training signal. Only compression with a loss on each latent reduces latency at nearly the accuracy of CoT.

\section{Continuous Space Reasoning}
\label{sec:continuous_reasoning}

\subsection{Scope}
\label{subsec:definition}
    Building upon the fundamental duality of language models, we consider \textit{continuous space reasoning} to encompass methodologies where reasoning is executed within a high-dimensional, continuous representational manifold. 
    Instead of projecting intermediate steps back into the discrete vocabulary space, this approach maintains \textit{uninterrupted vector trajectories} as the medium of internal computation, where the states $\mathbf{z}_1, \mathbf{z}_2, \ldots, \mathbf{z}_T \in \mathbb{R}^d$ evolve through successive computations without intermediate tokenization.
    The transitions between these states are governed by \textit{continuous state transformations}, parameterized operations $f_\theta: \mathbb{R}^d \rightarrow \mathbb{R}^d$ that map one latent state to the next within the manifold.

\subsection{Taxonomy of Architectures}
\label{subsec:taxonomy}
    We build on the frameworks of Yu et al.~\cite{yu2026latent} and Chen et al.~\cite{DBLP:journals/corr/abs-2505-16782} and propose a taxonomy with four dimensions: the \textit{architectural implementation} of the continuous space, the \textit{representation collapse} mode, the \textit{reasoning strategy}, and the \textit{integration lifecycle}.

    \subsubsection{Architectural Implementation}
    This dimension describes how a method builds the continuous states and connects them to the base model. We distinguish three categories. \textbf{Endogenous Continuous States} use the model's native hidden states directly, without external modules or dedicated trainable parameters. \textbf{Integrated Continuous Components} add trainable modules inside the base model. They extend the continuous space, keep the core model intact, and need no separate network. \textbf{Auxiliary Continuous Modules} add an external network with its own parameters. This network maps discrete inputs into a continuous space and projects the results back to discrete outputs.

    \subsubsection{Representation Collapse}
\begin{figure}[t]
    \centering
    \includegraphics[width=0.65\linewidth]{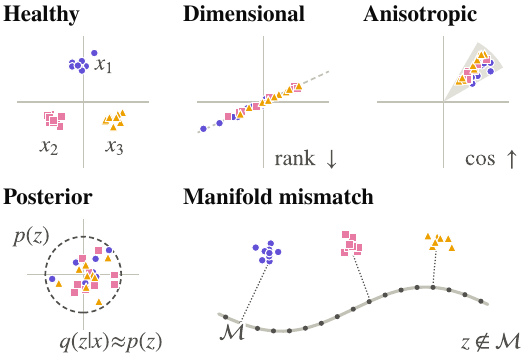}
    \caption{The four collapse modes on synthetic 2-D latents of three inputs $x_1, x_2, x_3$ (color and marker). Dimensional: the latents keep their variance but lie on a line, where the inputs overlap. Anisotropic: the latents lie in a narrow cone, so their mutual cosine is high. Posterior: the latents of all inputs follow the prior $p(z)$. Manifold mismatch: the latents stay distinct but lie off the manifold $\mathcal{M}$ of the token embeddings (gray dots).}
    \label{fig:collapse}
  \end{figure}

    This dimension describes how continuous representations degrade. We define four failure modes (Fig.~\ref{fig:collapse}) on the matrix $\mathbf{Z} \in \mathbb{R}^{n \times d}$ of the latents of $n$ inputs at one latent step, and we track their change across steps separately. 

    \paragraph{Dimensional Collapse}
    The latents keep their variance but lie in a low-dimensional subspace, where semantically distinct reasoning states can no longer be kept apart~\cite{jing2022understanding}. We measure it by the normalized effective rank: the exponentiated entropy of the normalized singular values of the centered $\mathbf{Z}$, divided by $\min(n, d)$.

    \paragraph{Anisotropic Collapse}
    The latents concentrate along a few dominant directions instead of spreading over $\mathbb{R}^{d}$, so the mean pairwise cosine between unrelated reasoning states stays high~\cite{ethayarajh-2019-contextual, DBLP:conf/iclr/GaoHTQWL19}. We measure the cosine without subtracting the mean. Centered measures such as IsoScore~\cite{DBLP:conf/acl/RudmanGRE22} separate a shared mean direction from a narrow spread around it.

    \paragraph{Posterior Collapse}
    The latent representations become input independent, $q(z \mid x) \approx p(z)$ ~\cite{DBLP:conf/nips/0001L22}. We define it functionally: the answer stops depending on the latents. We measure it by the share of correct answers lost when the latents are replaced by their mean over inputs. A second symptom is the loss of input variance, measured by the relative variance $r = \operatorname{tr}\operatorname{Cov}(\mathbf{z}) / \mathbb{E}\|\mathbf{z}\|^2$, which is 0 when all inputs share one latent. The modes can occur together. 

    \paragraph{Manifold Mismatch}
    A continuous state $z$ can be geometrically valid and still lie outside the learned token-embedding manifold $\mathcal{M}$. If $z \notin \mathcal{M}$, the model cannot reliably interpret $z$. Manifold mismatch is therefore a failure of decodability, measured by the cosine to the nearest token embedding and the norm relative to the token embeddings.

    \subsubsection{Reasoning Strategy}
    This dimension describes how a method uses the continuous space for multi-step computation.

    \paragraph{State Compression and Expansion}
    \textit{State compression} encodes an explicit reasoning trace of $N$ steps into $m \ll N$ continuous vectors. \textit{State expansion} works in the opposite direction. A function $g_{\text{exp}}$ enriches a sparse input $\mathbf{x}$ with $m$ latent vectors, over which the model reasons.

    \paragraph{Probabilistic Superposition}
    Standard decoding commits to one token $v \in \mathcal{V}$ per step. \textit{Probabilistic superposition} instead feeds back the probability-weighted sum of the top-$K$ token embeddings, $\mathbf{e}_t = \sum_{i=1}^{K} p_i \cdot \mathbf{v}_i$, so one forward pass can carry several trajectories in parallel. A discrete token carries at most $\log_2 |\mathcal{V}|$ bits, whereas a superposition is not bound by this limit~\cite{DBLP:journals/corr/abs-2505-23648}. The model emits a discrete output only at the final step.

    \paragraph{Recurrent State Refinement}
    This strategy applies a recurrent transformation $\mathbf{h}^{(r+1)} = f_{\text{rec},\theta}(\mathbf{h}^{(r)})$ for $T$ cycles. Each cycle adds computation without emitting a token, and the model projects the refined state to a discrete output only at the end. Implementations range from unrestricted looping of hidden states to teacher-guided unrolling of reasoning steps.

    \subsubsection{Integration Lifecycle}
    This dimension describes when a method introduces continuous reasoning and how it supervises it. Some methods build the capability during \textbf{pretraining}. Others add it during \textbf{fine-tuning} with supervised or reinforcement learning. Fine-tuning typically uses \textit{curriculum learning}, which replaces explicit steps with continuous ones step by step, or \textit{distillation-based alignment} with a CoT teacher. Finally, some methods add continuous reasoning only at \textbf{inference}, by changing the forward pass or the decoding procedure without gradient updates~\cite{yu2026latent}. We compare lifecycles by whether the model is trained on its continuous inputs, during pretraining or fine-tuning, or meets them only at inference.

\section{Methodological Comparison}
\label{sec:comparison}
    We organize the comparison by \textit{reasoning strategy} (Dimension 3), because the strategy determines what the continuous space does during reasoning. For each strategy, we summarize what existing methods report about degenerate latents and the effect of architecture and lifecycle. These reports do not settle a primary mode per strategy. Most methods report accuracy rather than the geometry of their latents, and those that measure geometry often do so in failed runs or ablations. Each subsection therefore ends with the mode that the mechanism of the strategy predicts, which we test in Section~\ref{sec:experiments}.

\subsection{State Compression and Expansion}
\label{subsec:compression_expansion}
    Compression methods work well only within a narrow range of compression rates. Accuracy drops under stronger compression~\cite{DBLP:journals/corr/abs-2601-21576, DBLP:conf/emnlp/ZhangZSLQDZCZ25, DBLP:journals/corr/abs-2505-16552}, stops improving above a compression ratio of about 0.2~\cite{DBLP:journals/corr/abs-2412-13171}, and does not transfer to compression factors outside the training range~\cite{DBLP:journals/corr/abs-2505-16552}.

\paragraph{Dimensional Collapse}
    No compression method reports the rank of its latents, but several report that compressing whole chains (\textit{macro-compression}) or single steps (\textit{micro-compression}) loses information that the answer needs~\cite{DBLP:journals/corr/abs-2601-21576, DBLP:conf/emnlp/ZhangZSLQDZCZ25, DBLP:journals/corr/abs-2505-16552}. ALiCoT gives a theoretical argument for part of the limit. If only the answer is supervised and it depends on interactions of order $r$, the gradient signal for these interactions decays as $\Theta(m^{-r})$ in the context length $m$, the required number of samples grows as $m^{2(r-1)}$ up to a logarithmic factor, and high-order interactions are drowned by the noise of lower-order ones~\cite{DBLP:journals/corr/abs-2601-21576}. ALiCoT argues that special training, which links each hidden step to a discrete step, helps keep the signals from fading~\cite{DBLP:journals/corr/abs-2409-08561, DBLP:journals/corr/abs-2601-21576}. Under stronger step compression, LightThinker loses accuracy and traces frequent errors to numbers dropped during compression~\cite{DBLP:conf/emnlp/ZhangZSLQDZCZ25}. CoLaR scales its compressed embeddings to avoid a distribution shift, yet its accuracy stays at or below that of explicit CoT~\cite{DBLP:journals/corr/abs-2505-16552}, and CCoT attributes its plateau to errors that grow with each latent step~\cite{DBLP:journals/corr/abs-2412-13171}.

\paragraph{Fixed Spaces and Anchoring}
    Compression into a fixed sentence-embedding space can be fragile. The authors of the Large Concept Model argue that SONAR is trained for local geometry, whereas next-sentence prediction needs global structure, and that small perturbations of a SONAR embedding can change its meaning after decoding~\cite{DBLP:journals/corr/abs-2412-08821}. Mixing latent tokens with text helps. Replacing all text CoT tokens with latent tokens lowers average accuracy from 37.9\% to 15.0\% on Llama-3.1-8B, and the authors argue that the remaining text tokens act as anchors~\cite{DBLP:conf/icml/SuZXJTZ25}.

\paragraph{State Expansion}
    Expansion methods move the bottleneck to the projection, to pretraining or to optimization at inference time~\cite{DBLP:conf/acl/00010ZM25, DBLP:conf/icml/KongZX00HSLXXW25, DBLP:journals/corr/abs-2502-08524}. SoftCoT injects soft thoughts from a small assistant model through a projection module. Its accuracy peaks at six soft thoughts and changes little with a larger assistant~\cite{DBLP:conf/acl/00010ZM25}. An amortized variational baseline shows severe posterior collapse despite KL annealing, which per-sample variational inference mitigates~\cite{DBLP:conf/icml/KongZX00HSLXXW25}.

\paragraph{Prediction}
    A latent that stands for $c$ steps must keep all combinations of these steps apart in one vector. A higher compression factor therefore lowers the effective rank and the decodable content of the latents while the model still reads them, so the primary mode of compression is dimensional collapse. An auxiliary module must project across the gap between assistant and base model. We therefore expect dimensional collapse across this projection and diminishing returns in the number of soft thoughts.

\subsection{Probabilistic Superposition}
\label{subsec:prob_superposition}
    Superposition delays the commitment to a token and carries several candidate trajectories in one mixed embedding~\cite{DBLP:journals/corr/abs-2505-15778, DBLP:journals/corr/abs-2505-23648}. This helps only if the embedding dimension is big enough to hold the superposed traces~\cite{DBLP:journals/corr/abs-2505-23648}. Off-the-shelf models do not keep the candidates apart. With a Soft Thinking input, their hidden states are almost the same as with its most probable token alone, and signs of superposition appear only in models trained from scratch~\cite{DBLP:journals/corr/abs-2604-06374}.

\paragraph{Anisotropic Collapse}
    A mixture is a weighted mean of token embeddings. When the token embeddings share a common component, averaging keeps it and cancels the parts in which the candidates differ, so broader mixtures of different inputs point in more similar directions. A random mixture of the same entropy would show the same effect, which we test. The embedding dimension also bounds how many candidates one embedding can hold: in the worst case, robust decoding of a superposition with budget $B$ over $v$ candidates requires $d = \Omega(B \log(v/B))$~\cite{DBLP:journals/corr/abs-2505-23648}.

\paragraph{Manifold Mismatch}
    A mixture fed back as input may leave the token-embedding manifold, which the model can decode. Training-free methods are the most exposed. Without an entropy-based stopping rule, Soft Thinking repeats concept tokens until it reaches the maximum length~\cite{DBLP:journals/corr/abs-2505-15778}. Raw hidden states lie on a different manifold than token embeddings, and feeding them back causes a distribution shift~\cite{deng2026llmlatentreasoningchain}. Probability-weighted mixtures reduce this mismatch without training~\cite{DBLP:journals/corr/abs-2505-15778}. Latents trained within the span of the vocabulary embeddings outperform raw hidden states but need a staged training schedule to stay stable~\cite{deng2026llmlatentreasoningchain}. Once the model is trained on continuous inputs, the embedding dimension limits the parallelism~\cite{DBLP:journals/corr/abs-2505-23648}, and more pondering steps help at a linear extra cost~\cite{zeng2026ponderlmpretraininglanguagemodels}. Training on continuous inputs thus moves the limit from decodability to capacity, but it does not remove the limit.

\paragraph{Prediction}
    Broader mixtures raise the mean cosine between latents, so the primary mode of superposition is anisotropic collapse. Fine-tuning on mixed inputs removes the decodability failure of training-free superposition but not its anisotropy.

\subsection{Recurrent State Refinement}
\label{subsec:recurrent_refinement}
    Recurrent methods update the hidden state repeatedly instead of generating long explicit traces.

\paragraph{Posterior Collapse}
    The most consistent report is a latent channel that the model does not use. Without its curriculum, Coconut is no better than a model without CoT~\cite{DBLP:journals/corr/abs-2412-06769}, and without its distillation loss, CODI treats explicit and continuous CoT as separate tasks~\cite{DBLP:conf/emnlp/ShenYZHDH25}. Under weak supervision of the latents, as in Coconut and CODI, accuracy stays high even when latent reasoning is disabled, and the answer tokens of Coconut attend to the question rather than to the latents~\cite{cui2026latent}. Stronger supervision reduces these shortcuts but also limits the diversity of the hypotheses that the latents hold~\cite{cui2026latent}. When Coconut uses more latents, they become nearly identical, decode mainly to numbers without the operators, and accuracy drops~\cite{DBLP:journals/corr/abs-2509-20317}. In a failed Huginn run, validation perplexity was the same for 1 and 32 iterations, because the model had learned to ignore its recurrent state~\cite{DBLP:journals/corr/abs-2502-05171}.

\paragraph{Anisotropic Collapse}
    Recurrence can also make the hidden states of different tokens identical. In another failed Huginn run, each iteration raised the correlation between token states until every token had the same hidden state, which the authors attribute to the initialization~\cite{DBLP:journals/corr/abs-2502-05171}.

\paragraph{Architecture and Lifecycle}
    The reports do not separate the collapse modes by architecture or lifecycle. Huginn, an endogenous model pretrained from scratch, showed both failures, but only in failed runs~\cite{DBLP:journals/corr/abs-2502-05171}. Looped transformers trained from scratch show no reported collapse, but their accuracy grows only with the logarithm of the effective depth~\cite{DBLP:conf/iclr/SaunshiDLKR25}. The fine-tuned Coconut and CODI bypass their latents under weak supervision~\cite{DBLP:journals/corr/abs-2412-06769, DBLP:conf/emnlp/ShenYZHDH25, cui2026latent}. In SCOUT, accuracy falls with depth for several ways of passing the state between iterations but not with an added cross-attention module~\cite{DBLP:journals/corr/abs-2505-24181}. Raw hidden states also lie outside the token-embedding manifold, so feeding them back exposes recurrent methods to manifold mismatch~\cite{deng2026llmlatentreasoningchain}. Coconut compares its latents with two baselines without latent content: pause tokens, which add positions~\cite{DBLP:conf/iclr/GoyalJRMKN24}, and stepwise internalization, which removes the CoT steps without replacing them~\cite{DBLP:journals/corr/abs-2405-14838}. We use both.

\paragraph{Prediction}
    A curriculum as in Coconut does not supervise the latents. With increasing depth, the latent state of a recurrent model fine-tuned in this way loses its input dependence, and later steps stop affecting the answer, so the primary mode is posterior collapse. Raw hidden-state feedback leaves the token manifold, while a learned projection keeps the latents on it.

\section{Controlled Experiment}
\label{sec:experiments}
    We test the predictions of Section~\ref{sec:comparison} in one controlled small-scale setting. All conditions share the backbone, the task, the training data and the diagnostics, so differences between conditions reflect strategy, architecture, lifecycle and supervision, not evaluation protocols.

\subsection{Setup}
\label{subsec:setup}
\paragraph{Task and Backbone}
    We fine-tune GPT-2 small~\cite{radford2019language} (124M parameters) on a synthetic arithmetic dataset. Each problem gives a start value and $N$ operations modulo 100 (add or subtract 1--9, multiply by 2 or 3), and explicit CoT writes one equation per operation. The intermediate values are known, so we can test whether the latents encode them. Each task has 10{,}000 training and 2{,}000 test problems and a separate validation split. We use $N{=}4$ and, trained separately, $N{=}6$. Every condition has at least three seeds, and up to five where the spread across seeds is large. Explicit CoT reaches 99.9 $\pm$ 0.2\% ($N{=}4$) and 99.2 $\pm$ 1.1\% ($N{=}6$), and a model without CoT reaches 3.7\% and 1.8\% (five seeds). The 4-step task is the main task; values for the 6-step task follow in parentheses. All experimental conditions start from the CoT model and train with AdamW (learning rate $10^{-4}$, weight decay 0.01, 100 warmup steps, gradient clipping at 1, batch size 32).\footnote{ \url{https://github.com/khashalavi/representation-collapse-continuous-reasoning}}  

\paragraph{Conditions}
    We re-implement each strategy in a minimal form. \textit{Recurrence} follows Coconut~\cite{DBLP:journals/corr/abs-2412-06769}: each curriculum stage replaces one more CoT step with a latent step. The endogenous variant feeds back the last hidden state, the integrated variant passes it through a learned projection, and an inference-only variant runs the loop on the CoT model. We selected the configuration on the validation split of the 4-step task among 22 settings (one or two latents per step, 3 to 12 epochs per stage, learning rates $3 \cdot 10^{-5}$ to $3 \cdot 10^{-4}$) and report three training budgets: 3, 6 and 12 epochs per stage ($1\times$, $2\times$, $4\times$). The main models are the endogenous variant at $4\times$ and the integrated variant at $2\times$, whose $4\times$ setting gained less than five percentage points on validation. \textit{Compression} follows CoLaR~\cite{DBLP:journals/corr/abs-2505-16552}: each latent predicts the mean embedding of the tokens of $c \in \{1, 2, N\}$ CoT steps, trained with a curriculum over 12 epochs and a mean squared loss on each generated latent. As a supervision control, we remove this loss at $c{=}1$, so that the generated latents are trained only through the answer. To test whether the latents or their generation cause the failure, we also feed the gold compressed latents, computed from the CoT, in place of the generated ones. For a fair comparison, note that at $4\times$, recurrence trains with four ($N{=}6$: six) times as many epochs as compression at $c{=}1$. \textit{Superposition} follows Soft Thinking~\cite{DBLP:journals/corr/abs-2505-15778}: each input mixes the top-$K$ token embeddings at temperature $T$ ($K \in \{3, 10, 50\}$, $T \in \{1, 2, 4, 8\}$), at inference only or after fine-tuning on the model's own mixtures. \textit{Expansion} follows SoftCoT~\cite{DBLP:conf/acl/00010ZM25} with a frozen DistilGPT-2 assistant~\cite{sanh2019distilbert} and $k \in \{1, N, 2N\}$ soft thoughts. As \textit{baselines}, pause tokens feed one learned vector at every latent position, and stepwise internalization (iCoT) deletes the CoT steps stage by stage without latent positions; both use the curriculum and budget of the endogenous model at $4\times$.

\paragraph{Diagnostics}
    We compute every diagnostic over the latents of the whole test set at each latent step: the normalized effective rank, the mean pairwise cosine, the relative variance, also after scaling every latent to unit length so that norm growth cannot mimic a loss of variance, and the measures of manifold mismatch. Usage is measured by mean ablation. Reliance is the share of correct answers lost when all latents are replaced by their mean, and \textit{tail ablation} replaces all latents from step $t$ on. Tail ablation from the second step tests whether the later steps matter, also when several steps hold the same information, which single-step ablation misses. A linear probe is a simple classifier that tries to decode the start value, the operations and the intermediate values from the latent representations. The score is the accuracy at the best latent step, averaged over these values. Guessing at random gives 0.13, and perfect classification gives 1. We check the probes with held-out step selection, a control task~\cite{DBLP:conf/emnlp/HewittL19} and shuffled labels. For superposition, we compare with random mixtures of $K$ tokens whose weights have the same entropy. A condition counts only if its accuracy exceeds that of no-CoT by at least five percentage points. We compare conditions with paired or Welch $t$-tests over seeds.

\paragraph{Signatures}
    Before the reported run, we assign each strategy the collapse mode predicted in Section~\ref{sec:comparison} and define a test that compares the diagnostics at a low and a high value of the strategy's parameter: mixture breadth $K$, compression factor $c$, or latent step $t$. A change counts as a collapse only if it exceeds 99\% of the changes between two random halves of the test set (5{,}350 comparisons): a rank drop of 5\% or a cosine rise of 12.7\% of its distance to 1. Together, these thresholds flag 1.4\% of the comparisons. We add bootstrap confidence intervals and a negative control. Because the test remains exploratory, we report the signature of each condition: the changes in effective rank, mean cosine and relative variance, and the answers lost.

  \begin{figure}[t]
    \centering
    \includegraphics[width=\linewidth]{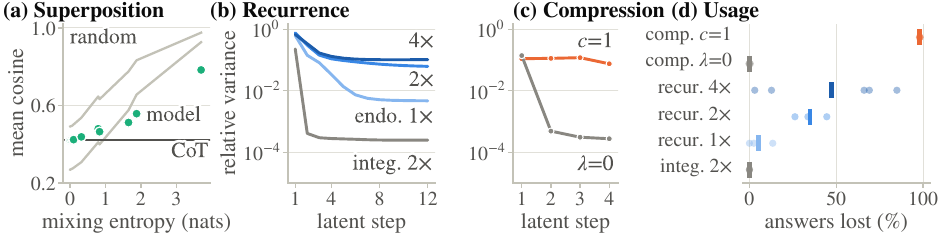}
    \caption{One panel per strategy on the 4-step task. Thin lines and small dots: single seeds; thick lines and bars: mean over seeds. (a)~Superposition at inference: mean cosine between latents vs.\ mixing entropy for $K \in \{3, 10, 50\}$ and $T \in \{1, 2, 4, 8\}$, for the model (dots) and for random mixtures of vocabulary (lower edge) and CoT tokens (upper edge) with the same entropy; percentages: accuracy at $T{=}8$. (b)~Recurrence: relative variance of the latents across inputs per latent step (12-step budget; shaded: beyond the $N$ trained steps), endogenous variant at three training budgets and integrated variant at $2\times$. (c)~Compression at $c{=}1$ with and without ($\lambda{=}0$) the loss on each latent, on the axis of (b). (d)~Usage: share of correct answers lost when every latent after the first is replaced by its mean; right: mean.}
    \label{fig:results}
  \end{figure}

  \begin{figure}[t]
    \centering
    \includegraphics[width=0.6\linewidth]{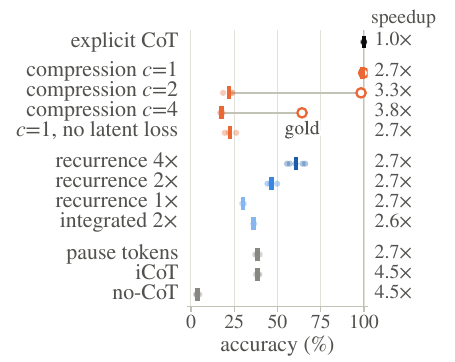}
    \caption{Accuracy on the 4-step task: one dot per seed, bar at the mean. Open markers: compression read from gold instead of generated latents. Right: speedup over explicit CoT at batch size 64.}
    \label{fig:accuracy}
  \end{figure}

\subsection{Results}
\label{subsec:results}
\begin{figure}[t]
    \centering
    \includegraphics[width=0.6\linewidth]{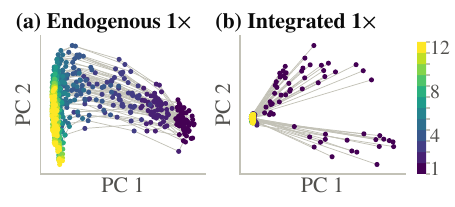}
    \caption{Latent trajectories of the recurrent models at $1\times$ on the 4-step task in the first two principal components (12-step budget, seed 0, 60 problems). Gray lines connect the latent steps of one problem; the color marks the step.}
    \label{fig:pca}
  \end{figure}

\begin{figure}[t]
    \centering
    \includegraphics[width=0.6\linewidth]{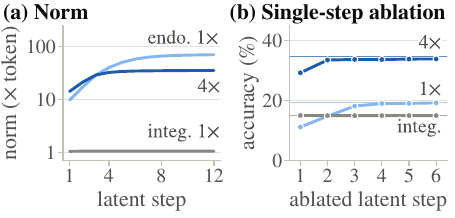}
    \caption{Recurrence per latent step on the 6-step task, mean over seeds. (a)~Norm of the latents relative to the token embeddings (12-step budget). (b)~Accuracy when the latent of one step is replaced by its mean (6-step budget); thin lines: accuracy without ablation.}
    \label{fig:steps}
  \end{figure}

\paragraph{Recurrence and Training Budget}
    More training raises the accuracy of endogenous recurrence from 30.1 $\pm$ 0.5\% ($1\times$) to 46.6 $\pm$ 2.9\% ($2\times$) and 60.7 $\pm$ 4.5\% ($4\times$, five seeds; Fig.~\ref{fig:accuracy}) and shrinks its collapse. In four of five seeds, the relative variance at the twelfth latent step rises from below 0.01 to 0.12--0.13 (Fig.~\ref{fig:results}b), and the norm falls from about 100 to 38--47 times the token norm. Ablating every step after the first costs 5\%, 35\% and 47\% of the correct answers (Fig.~\ref{fig:results}d). At $4\times$, three seeds use their later steps (66--85\% lost), whereas two rely on the first step alone (3\% and 13\% lost; a budget of one step already gives 50--52\%) and are the least accurate. Budgets beyond $N$ lower the accuracy (61\% at four steps, 48\% at twelve). With a learning rate three times as high, the endogenous model collapses completely (reliance 0.02). The integrated variant ignores its latents at every budget (reliance at most 0.01) and maps them to one point after the first step (relative variance below 0.001; Fig.~\ref{fig:pca}b) without any norm growth, whereas the endogenous trajectories converge to a common region more slowly (Fig.~\ref{fig:pca}a). On the 6-step task, the endogenous model reaches 19.3\%, 29.8\% and 34.8 $\pm$ 2.7\% (four seeds) at the three budgets, its norm grows to 70 times the token norm at $1\times$ and to 35 times at $4\times$ (Fig.~\ref{fig:steps}a), its later steps together cost 35\% of the answers at $4\times$, and the integrated model reaches 14.9\% and 23.8\% at $1\times$ and $2\times$.

\paragraph{Supervision Control and Baselines}
    Without its latent loss, compression at $c{=}1$ falls from 99.2 $\pm$ 0.6\% to 22.5 $\pm$ 3.3\% and ignores its latents (reliance 0.00; Fig.~\ref{fig:accuracy}), like integrated recurrence at the same budget (23.2\%). Its relative variance falls from 0.14 to 0.0003 over the four steps (Fig.~\ref{fig:results}c), and its generated latents no longer resemble the gold ones (cosine 0.14 instead of 0.98). Integrated recurrence is as accurate as pause tokens (36.2 $\pm$ 0.3\% vs.\ 38.3 $\pm$ 1.3\%, $p = 0.13$) and as iCoT (38.6 $\pm$ 1.0\%), and more pause positions have no effect (38.4\% for 1 to 12). Endogenous recurrence at $4\times$ beats pause tokens by 22.4 percentage points (95\% CI [11.4, 33.3], $p = 0.013$, paired over three seeds) and falls to 4.3\% when its latents are held constant. This ordering, CoT $>$ recurrence $>$ pause tokens $\approx$ no latents $>$ no-CoT, matches Coconut with GPT-2 on GSM8k (42.9\%, 34.1\%, 24.1\%, 21.6\%, 16.5\%), where our pause tokens and iCoT correspond to its curriculum ablations ``pause as thought'' and ``w/o thought''~\cite{DBLP:journals/corr/abs-2412-06769}.

\paragraph{Superposition}
    The mean cosine between latents rises with the mixing entropy (Spearman $\rho = 0.98$ on both tasks), from 0.42 for explicit CoT to 0.78 at $K{=}50$, $T{=}8$ (Fig.~\ref{fig:results}a). Random mixtures of the same entropy rise in the same way ($\rho \geq 0.98$) and end even more aligned (0.93 for vocabulary and 0.98 for CoT tokens). Once that direction is removed, the latents do not collapse: IsoScore stays at 0.01, and the effective rank rises from 0.13 to 0.38. The model fails at strong mixing (51.4\% at $K{=}10$, $T{=}8$; 1.4\% at $K{=}50$, $T{=}8$), where its inputs shrink to about half the token norm and 89\% of the runs never stop. Fine-tuning on its own mixtures raises accuracy by 34.1 and 58.7 percentage points ($p \leq 0.002$; $N{=}6$: 30.7 and 10.6 percentage points, $p \leq 0.024$) and removes most runs that never stop, while the cosine follows the slightly lower entropy of the fine-tuned mixtures.

\paragraph{Compression}
    Gold latents keep 98.3\% accuracy at $c{=}2$ and 64.2\% at $c{=}4$ (Fig.~\ref{fig:accuracy}; $N{=}6$: 37.1\% at $c{=}6$). The effective rank falls from 0.155 to 0.126, while the model still reads the latents (reliance $\geq 0.82$). The latents that the model generates itself work only at $c{=}1$, with 99.2 $\pm$ 0.6\% (83.4 $\pm$ 20.8\% over five seeds: 96, 96, 82, 95 and 48\%). At $c{=}2$, accuracy drops to 22.0\%. The model still reads these latents (reliance 0.87), but they carry less input-specific variance than gold latents (0.052 vs.\ 0.075) and fewer intermediate values (probe 0.17 vs.\ 0.64). The failed 6-step seed shows the same pattern at $c{=}1$. In the last curriculum stage, its answer loss is normal on gold latents (0.016) but reaches 1.15 on its own latents, against 0.31--0.52 for the other seeds.

\paragraph{Usage and Signatures}
    Tail ablation removes every latent from the second step on, not only the last one. Compression at $c{=}1$ needs its later latents: removing them from the second step on costs 98\% of the correct answers (Fig.~\ref{fig:results}d), although removing the last step alone costs nothing and the second-to-last alone lowers accuracy to 3--26\%. With tail ablation, the calibrated test returns posterior collapse only where the answer ignores the later latents: integrated recurrence, compression without its latent loss, endogenous recurrence at $1\times$ on the 4-step task, and three single seeds at larger budgets, among them the two first-step seeds. It still labels the working compression model dimensional, because its first and last latents hold different content, the start value and the first operation against a computed value. Comparing the first with the last step therefore cannot separate a working channel from a failing one. Single-step ablation misses usage as well: on the 6-step task at $4\times$, every single step after the first costs about one point, whereas all of them together cost 35\% (Fig.~\ref{fig:steps}b).

  \begin{figure}[t]
    \centering
    \includegraphics[width=0.6\linewidth]{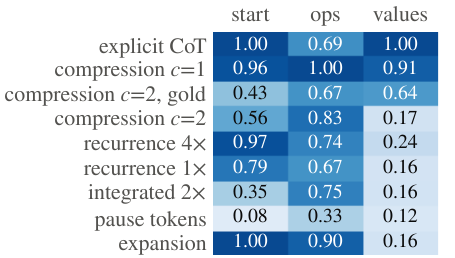}
    \caption{Linear-probe accuracy on the 4-step task, mean over seeds, at the best latent step: start value (chance 0.11), operations (mean over op1--op4, chance 0.35) and intermediate values (mean over $v_1$--$v_4$, chance 0.13). Values of explicit CoT are probed at every token position. Recurrence: endogenous variant; pause tokens at the $4\times$ budget; expansion with $k{=}4$ soft thoughts.}
    \label{fig:probes}
  \end{figure}

\paragraph{Encoded Content}
    Explicit CoT encodes the intermediate values at its value tokens (1.00), which hold the result of that calculation step, and compression at $c{=}1$ encodes them in its latents (0.91; $N{=}6$: 0.88; Fig.~\ref{fig:probes}). The recurrent latents encode the start value and the operations, but the intermediate values only weakly (0.16 at $1\times$, 0.24 at $4\times$; $N{=}6$: at most 0.16). The integrated latents and the soft thoughts encode no intermediate value (at most 0.16), and pause tokens nothing beyond chance. Choosing the step on held-out data changes these numbers by at most 0.01 (not computed at $4\times$). On the control task, selectivity is 0.69 for compression and 0.85 for CoT but negative for recurrence.

\paragraph{Efficiency}
    With $N$ latent positions, compression at $c{=}1$, both recurrent variants and pause tokens cost the same. They run 3.2 times faster than explicit CoT at batch size 1 (3.6) and 2.7 times at batch size 64 (2.8--2.9). At this cost, the accuracy decides: compression reaches 99\%, endogenous recurrence 61\%, and the models that ignore their latents 36--38\% (Fig.~\ref{fig:accuracy}). iCoT is 1.7 times faster still at 39\%. Superposition runs slightly slower than CoT (0.92--0.95 times). Peak memory is 1.2--1.7\,GB for every condition, so at 124M parameters the weights dominate it.

\paragraph{Label-Free Detection}
    Statistics over the 2{,}000 test inputs flag unused channels without labels; we did not test smaller batches. The relative variance separates runs whose later steps are unused (tail ablation costs less than 20\%) with an AUROC of 0.89 [0.84, 0.94] over 185 runs (0.87 [0.78, 0.94], 164 runs), and within recurrence its decay over the steps reaches 0.91 (0.82). A decay threshold fixed on the 4-step task flags 84 of 108 failing 6-step runs (more than 10 points below CoT) and 4 of 56 others. The failed compression seed is not visible, because its failure lies in the generator.

\paragraph{Chain Length}
    The longer chain lowers the accuracy of the collapsed conditions by a third or more: endogenous recurrence falls from 30.1\% to 19.3\% ($1\times$) and from 46.6\% to 29.8\% ($2\times$), integrated recurrence from 23.2\% to 14.9\% and from 36.2\% to 23.8\%, and superposition at $K{=}10$, $T{=}8$ from 51.4\% to 33.9\% (Welch, $p \leq 0.016$). At $4\times$, endogenous recurrence loses 43\% (60.7\% to 34.8\%, $p < 0.001$).

\paragraph{Failed and Partial Predictions}
    The posterior collapse predicted for recurrence holds for the integrated variant at every budget, but endogenous recurrence collapses only partly, and less with more training. The pilot run had led us to expect that no trained latent encodes the intermediate values, but compression at $c{=}1$ does, and the recurrent latents at $4\times$ encode them weakly. Finally, our expansion condition never used its soft thoughts (reliance 0), so we draw no conclusion about expansion methods. 

\section{Analysis}
\label{sec:analysis}

\paragraph{Latent supervision decides how fast and how reliably the channel forms}
    With a loss on each latent, compression forms a working channel at the smallest budget in seven of eight seeds. Without this loss, the same code yields the equivalent of pause tokens. Raw hidden-state feedback forms a channel without it, but only with four to six times the epochs, and only in part: three of five seeds use the chain on four steps, and on six steps no seed exceeds 39\%. This matches the argument of ALiCoT that, without supervision of each step, the training signal for high-order dependencies decays (Section~\ref{subsec:compression_expansion}), and the report that weak supervision invites shortcuts~\cite{cui2026latent}. The seeds that rely only on the first latent are such a shortcut: they reach answers without using the later steps of the chain.

\paragraph{A collapsed channel behaves like pause tokens}
    Compression without its latent loss matches integrated recurrence at the same budget (22.5\% vs.\ 23.2\%), integrated recurrence matches pause tokens and iCoT (36--39\%), and all of them stay far above no-CoT (3.7\%). Their residual accuracy therefore comes from the curriculum, which teaches the model to compute the answer internally, not from the latent positions. A plausible reason why the integrated variant collapses at every budget, which we did not test, is that a learned projection can map every state to one vector, whereas raw hidden-state feedback cannot do so as easily.

\paragraph{The strategy shapes the signature, and part of it is arithmetic}
    Superposition raises the mean cosine because a mixture keeps the shared direction of the token embeddings, as the random mixtures show. Its real failure is reading inputs near the centroid of the embeddings, which fine-tuning repairs. Compression loses rank and gains cosine together as $c$ grows, and it fails in the generator before the representation. Endogenous recurrence loses input variance and grows in norm over the steps, while the answer can still depend on the later steps. The modes co-occur, so one label per strategy hides more than it shows.

\paragraph{Architecture and lifecycle move the collapse}
    Raw hidden-state feedback leaves the token manifold, up to 100 times the token norm at $1\times$ and 38--47 times at $4\times$, whereas a learned projection stays on it and collapses after one step. Norm growth thus accompanies the collapse of the endogenous model but does not cause it. The relative variance of unit-length latents falls just as much (0.64 to 0.004), and the integrated variant collapses without any norm growth. Without training, the recurrent loop and strongly mixed superposition fail through manifold mismatch. Fine-tuning repairs this reading failure but not the arithmetic anisotropy of mixtures.

\paragraph{Implications for deployment}
    A loss on each latent is the most effective safeguard. The step budget should match the chain length, because extra steps lower accuracy. The decay of the relative variance over a sample of inputs flags collapsed channels without labels, but only labels for intermediate values on a sample catch a generator that writes wrong values. Even supervised compression is unstable during training: one of five 6-step seeds fails. With $N$ latent positions, compression, recurrence and pause tokens cost the same, so accuracy, not latency, decides.

\section{Limitations}
\label{sec:limitations}
    Our study uses one 124M backbone, synthetic arithmetic and minimal re-implementations. It therefore tests mechanisms in this setting, not published systems or larger models. The accuracy of endogenous recurrence still rises at the largest budget. Gold compressed latents contain the final step, so their accuracy measures readability, not latent reasoning. Our expansion condition did not learn, and we did not test pretraining. The two chain lengths come from separately trained models, and timing comes from one GPU.

\section{Conclusion}
\label{sec:conclusion}
    In a controlled small-scale study, representation collapse in continuous space reasoning depended on how the latents are trained: in compression, removing the supervision on each latent collapsed the channel. A loss on each latent let compression keep the accuracy of CoT at about a third of its latency. Without this loss, the latents either collapsed into the equivalent of pause tokens or formed slowly and only in part.

    The predictions of Section~\ref{sec:comparison} held only in part. Integrated recurrence showed the predicted posterior collapse, and training-free superposition failed through manifold mismatch, which fine-tuning repaired. The rise in cosine under superposition, however, follows from the arithmetic of mixing, compression lost some rank but failed first in its generator, and endogenous recurrence collapsed only partly. The modes co-occurred in recurrence, compression and superposition. The taxonomy therefore describes how a collapse looks, whereas in compression the supervision of each latent decided whether the channel worked.

    Three practical points follow. A continuous method should be compared with pause tokens and iCoT, because the curriculum alone recovers much of the accuracy without any latent content. A rise in cosine should be compared with random mixtures of the same entropy before it is read as collapse. Batch statistics flag unused channels without labels, but only labels for intermediate values catch a generator that writes wrong values. Future work should test these regularities on larger models and natural-language tasks, and measure how much training weakly supervised channels need to form.


\section*{Acknowledgment}
This research has been partially funded by the Lamarr Institute for Machine Learning and Artificial Intelligence, which is funded by the Federal Ministry of Research, Technology and Space (BMFTR) and the state of North Rhine-Westphalia.

The authors used AI models (Claude from Anthropic and GPT from OpenAI) to assist with code generation and with language and figure editing of the manuscript. All AI-assisted content was reviewed and verified by the authors.

\bibliographystyle{unsrtnat}
\bibliography{references}

\end{document}